\documentclass[11pt]{article}

\usepackage[final]{acl}

\usepackage{times}
\usepackage{latexsym}

\usepackage[T1]{fontenc}
\usepackage[utf8]{inputenc}

\usepackage{microtype}

\usepackage{inconsolata}

\usepackage{graphicx}
\usepackage{amsmath} 
\usepackage{amssymb}
\usepackage{booktabs}
\usepackage[table]{xcolor}
\usepackage{float}

\title{The Semantic Structure of Frame-Based Embedding Spaces}

\author{Bach Phan-Tat \\
  Department of Linguistics / KU Leuven \\
  \texttt{ttbach.phan@kuleuven.be} \\}

\begin{document}
\maketitle
\begin{abstract}
Distributional semantic models typically represent lexical meaning through co-occurrence with other lexical items. In this study, we explore an alternative definition of distributional context based on semantic frames, constructing lexical representations solely from word--frame co-occurrences. Using both count-based and predictive models, we investigate the linguistic organisation of the resulting semantic spaces. Evaluation on WordSim-353 reveals stronger alignment with similarity than relatedness judgements, with count-based representations outperforming Skip-gram with Negative Sampling (SGNS) models across all evaluated benchmarks. Our analyses show that lexical items sharing their most frequent frames exhibit significant cohesion, while conceptually related frames form broader groupings that partially align with the relational structure encoded in FrameNet. Within these groups, finer-grained patterns reflect lexical semantic and functional similarities. These findings demonstrate the potential of semantic frames as distributional contexts and highlight how context definition shapes the semantic structure of lexical representations.
\end{abstract}

\section{Introduction}

Distributional semantic models (DSMs) represent lexical meaning through patterns of co-occurrence. The captured semantic information depends not only on the learning algorithm but also on the definition of the linguistic context. In many distributional models, contextual features are derived from lexical items, with co-occurrence defined through either linear proximity or syntactic relations. In particular, whereas linear-context embeddings tend to exhibit stronger topical associations, dependency-based models produce representations that emphasise functional similarities between words \cite{levy_dependency-based_2014, pado_dependency-based_2007, baroni_distributional_2010}.

However, distributional contexts do not have to be restricted to lexical items. The Distributional Memory framework \cite{baroni_distributional_2010} provides a general architecture for relational distributional representations, while \citet{levy_dependency-based_2014} generalise predictive distributional models (SGNS) to accommodate arbitrary contexts. Building on these perspectives, the present study explores the use of semantic frames as distributional contexts. Rather than characterising lexical meaning through co-occurrence with other lexical items, we represent lexical items through the semantic frames they participate in, either as the Frame Trigger or as one of the Frame Elements. By abstracting away from individual contextual words, we aim to capture distributional information at a more conceptual level.

Previous research has tried to combine distributional semantics with Frame Semantics, primarily by using distributional representations of lexical items to construct semantic frame representations and investigate cross-lingual frame correspondence \cite{sikos-pado-2018-using}, or by examining the relationship between frame membership and distributional similarity \cite{abdelzaher_comparing_2020}. However, to our knowledge, no previous study has used semantic frames themselves as distributional contexts for learning word embeddings. In particular, little is known about what aspects of lexical meaning are captured when distributional contexts are defined at the level of semantic frames rather than lexical items.

In this study, we construct frame-based word embeddings and investigate two questions\footnote{The codes for preprocessing, parsing the data, constructing and exploring the semantic spaces as well as the experiments outputs could be found here: \url{https://anonymous.4open.science/r/Frame_Emb-D099/}} 1) what aspects of lexical meaning are captured by frame-based distributional contexts, and 2) how lexical items are organised in the resulting semantic spaces.

\section{Related Work}

\subsection{Distributional Semantics}

A long-standing tradition in computational semantics builds on the Distributional Hypothesis \cite{firth_synopsis_1957}. With advances in computational modelling, distributional information has been represented in various forms, from sparse count-based vectors \cite{bullinaria_extracting_2007, gulordava_distributional_2011, schutze_automatic_1998} to dense predictive neural embeddings \cite{baroni_dont_2014, bojanowski_enriching_2017, levy_dependency-based_2014, mikolov_efficient_2013, pennington_glove_2014} and contextualised token-level models \cite{devlin_bert_2019}.

Alongside these methodological developments, researchers have also explored different definitions of distributional context. While traditional distributional models typically rely on linear contexts defined by neighbouring words, subsequent approaches have explored alternative context definitions, including document-based and syntactic contexts \cite{lenci_comparative_2022, levy_dependency-based_2014, pado_dependency-based_2007}. The notion of context has even been extended beyond textual information to other modalities. For example, \citet{bruni_multimodal_2014} incorporate visual features extracted from images into distributional semantic models. These developments demonstrate that distributional representations need not be restricted to lexical co-occurrence.

\subsection{Frame Semantics}

Frame Semantics was introduced by \citet{fillmore_frame_1982} as a theory of meaning in which words are understood relative to structured background knowledge called frames. A frame represents a conceptual scene (e.g., \textit{Commercial\_transaction, Motion}) that specifies the key participants, relations, and typical inferences involved. The meaning of a lexical unit is not just a standalone definition, but a particular way of evoking a frame and profiling parts of it. For example, \textit{buy, sell, pay}, and \textit{cost} evoke different but related frames within the broader conceptual domain of commercial transactions, each highlighting different roles and perspectives. Frames are characterised by frame elements that represent the participants and other conceptual components of the scene (e.g., \textit{Buyer, Seller, Goods, Money}).

The theory is operationalised in resources such as FrameNet \cite{baker_framenet_2014}, which catalogues frames, frame elements, and the lexical units that evoke them, along with annotated examples. Because of its structured representation of conceptual situations and their participants, Frame Semantics has supported applications in semantic parsing, information extraction, and linguistic analysis \cite[e.g.,][]{law_diachronic_2019, li_joint_2019, marzinotto_semantic_2018, robin_identifying_2023, vais_diachronic_2022}.

\subsection{Frame-based Distributional Semantics}

Previous studies have explored the intersection between distributional semantics and Frame Semantics from several perspectives. Distributional representations have been used to expand FrameNet through lexical unit induction \cite{pennacchiotti-etal-2008-automatic}, enrich frame representations with corpus-derived semantic information \cite{faralli-etal-2018-enriching}, and support automatic frame identification and induction \cite{hermann-etal-2014-semantic, yamada-etal-2021-semantic, yamada-etal-2023-semantic}. Other studies have used distributional representations of lexical items to construct frame representations and investigate cross-lingual frame correspondence \cite{sikos-pado-2018-using, baker-lorenzi-2020-exploring}. From a more linguistic perspective, researchers have examined the relationship between distributional and frame-semantic properties of lexical items \cite{kleinbauer_comparing_2018, abdelzaher_comparing_2020}.

Overall, previous studies have primarily used distributional information to model, induce, or analyse frame-semantic structures. In contrast, we use semantic frames themselves as distributional contexts for constructing lexical representations, providing an alternative operationalisation of the Distributional Hypothesis at a more conceptual level.

\section{Data and Models}

\subsection{Data}
We used WikiText-103 \cite{merity_pointer_2016}, a large-scale English language modelling corpus comprising approximately 103 million tokens extracted from Wikipedia articles. Its size, linguistic diversity, and public availability make it suitable for training frame-based embeddings, which require sufficient observations of lexical items across different semantic frames. The corpus was first preprocessed and subsequently frame-parsed using SF \cite{phantat2026synflowmultidimensionaldiachronicsemantic, phan-tat_synflow_2025}. The full data processing procedure is detailed in Appendix~\ref{sec:appendix_data}.

\subsection{Models}
From now on, a lexical item refers to a corpus-derived lemma, rather than a FrameNet lexical unit defined by its association with a particular semantic frame. Semantic frames serve as distributional contexts, with each frame corresponding to a context feature in the count-based models.

We construct distributional models from co-occurrence pairs $(w,f)$, where $w$ is a lexical item and $f$ is a semantic frame. A co-occurrence is recorded whenever a lexical item evokes a frame or occurs as part of one of its frame elements. For example, in the sentence \textit{John bought a car}, \textit{bought} evokes the \textsc{Commerce\_buy} frame, with \textit{John} filling the \textsc{Buyer} frame element and \textit{a car} filling the \textsc{Goods} frame element. The resulting co-occurrence pairs are (John, Commerce\_buy), (buy, Commerce\_buy), and (car, Commerce\_buy). Only lexical items with a marginal frequency of at least 100 are retained (Appendix~\ref{sec:appendix_vocabulary}).

We construct 3 models from these co-occurrence counts:
\begin{itemize}
    \item PPMI, which represents lexical items through their explicit associations with semantic frames,
    \item PPMI-SVD, which reduces the PPMI matrix to 300 dimensions using truncated singular value decomposition,
    \item SGNS, which learns 300-dimensional lexical embeddings using semantic frames as contexts.
\end{itemize}

The detailed training procedures and hyperparameter settings are provided in Appendix~\ref{sec:appendix_count-training} and Appendix~\ref{sec:appendix_sgns-training}.
  
\section{Experiments and Results}

\subsection{Lexical Semantic Evaluation}
We first investigate what aspects of lexical meaning are captured by frame-based embeddings using WordSim-353 \cite{finkelstein_placing_2002} and SimLex-999 \cite{hill_simlex-999_2015}, 2 classic benchmark datasets for evaluating word embedding models. We also distinguish between the similarity and relatedness subsets of WordSim-353 \cite{agirre_study_2009} to examine whether frame-based models capture lexical similarity or broader semantic associations. For each benchmark, we compute Spearman's rank correlation between the cosine similarities of word pairs and human judgements. Word pairs without valid representations are excluded. 

Overall, frame-based embeddings show substantial alignment with human semantic judgements. The count-based frame models achieve relatively competitive performance on WordSim-353 and SimLex-999 compared with previously reported word embedding models, as shown in Table~\ref{tab:lexical_semantic_leaderboard}. Although semantic frames characterise conceptual scenes rather than pairwise lexical semantic relations directly, distributions over these frames alone can capture substantial lexical semantic information.

\begin{table}[htbp]
\centering
\small
\begin{tabular}{lrrrr}
\hline
Model & WS-All & WS-Sim & WS-Rel & SimLex \\
\hline
PPMI     & \textbf{.586} & \textbf{.719} & \textbf{.454} & \textbf{.353} \\
PPMI-SVD & .574 & .712 & .449 & .349 \\
SGNS     & .320 & .478 & .163 & .256 \\
\hline
Coverage & 326/352 & 192/203 & 234/252 & 963/999 \\
\hline
\end{tabular}
\caption{Spearman's rank correlations and evaluation coverage
on WordSim-353 and SimLex-999.}
\label{tab:lexical_semantic_evaluation}
\end{table}

To better understand the nature of the semantic information captured, we further examine the distinction between semantic similarity and relatedness. Because semantic frames encompass conceptually related but functionally distinct lexical items, one might expect frame-based models to capture broader semantic relatedness rather than lexical similarity alone. However, as shown in Table~\ref{tab:lexical_semantic_evaluation}, all 3 models achieve higher correlations on the similarity subset than on the relatedness subset of WordSim-353. This demonstrates that shared distributions over conceptual situations may be more indicative of semantic similarity than of topical relatedness. 

Across all benchmarks, the 2 count-based models outperform SGNS, with direct PPMI achieving the highest correlations. The differences between PPMI and PPMI-SVD are relatively small, suggesting that much of the lexical semantic information captured by frame-based co-occurrences is retained after dimensionality reduction. These results further show that predictive models do not necessarily outperform count-based alternatives in lexical semantic evaluation, in line with previous findings \cite{lenci_comparative_2022}. 

\subsection{Global Organisation}

We next investigate how lexical items are globally organised in frame-based semantic spaces.

\paragraph{Frame-level organisation.}
Given the use of semantic frames as contexts, we hypothesise that \textit{lexical items co-occurring with the same frames tend to be located close to one another}. Although theoretically motivated, such organisation is \textbf{not guaranteed}, as PPMI weighting and SGNS training may alter the structure of the underlying frame distributions.

\begin{figure*}[htbp]
    \centering
    \includegraphics[width=.7\textwidth]{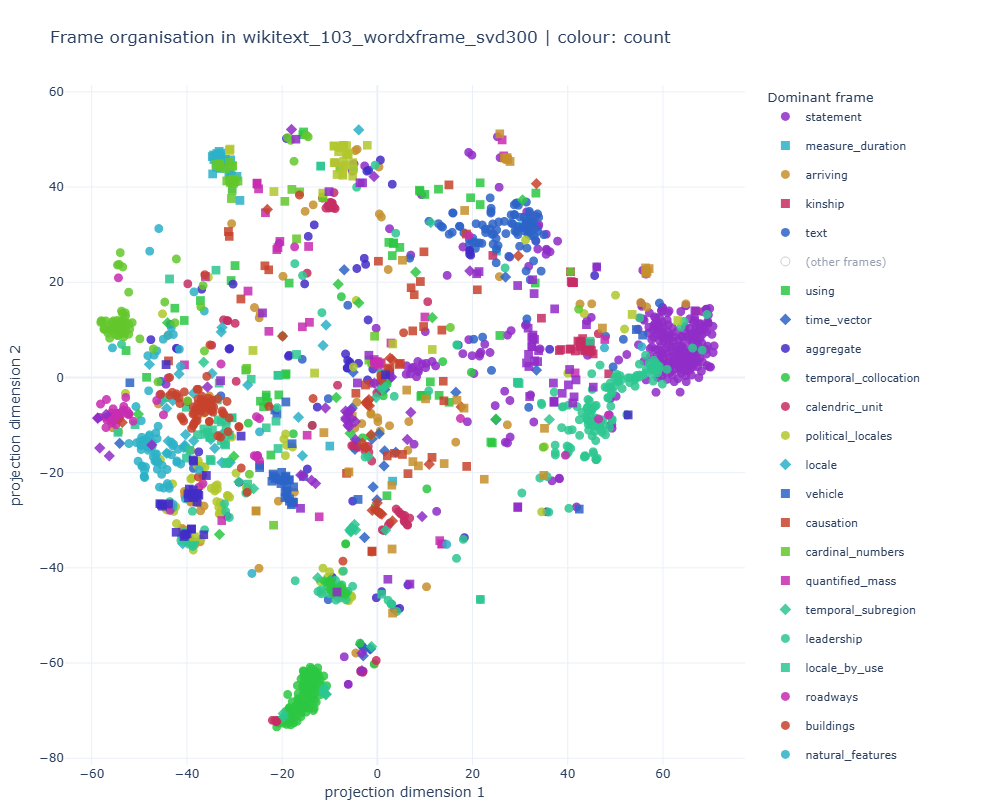}
    \caption{t-SNE visualisation of the 5000 most frequent lexical items, coloured according to their dominant frames. Model: PPMI-SVD}
    \label{fig:frame_global_org}
\end{figure*}

To explore this hypothesis, we select the 5000 most frequent lexical items for each model and project their vectors into a 2D space using t-SNE. Each lexical item is coloured according to its dominant frame, defined as the frame with which it most frequently co-occurs. Visual inspection (Figure~\ref{fig:frame_global_org}) reveals a clear tendency for lexical items sharing the same dominant frame to occupy similar regions of the semantic space.

To quantify this observed organisation, we compute the mean pairwise cosine similarity between lexical items within each dominant-frame group in the original embedding space. To reduce the influence of small groups, we restrict the analysis to frame groups containing at least 10 lexical items. The resulting similarities are macro-averaged across all retained groups. We assess statistical significance using 1000 permutations, randomly reassigning lexical items to groups while preserving group sizes. We additionally conduct individual permutation tests for the same frame groups, applying Benjamini--Hochberg correction for multiple comparisons.

\begin{table}[htbp]
\centering
\small
\begin{tabular}{lrrrr}
\hline
Model & Obs. & Null & $\Delta$ & Sig. \\
\hline
PPMI     & .231 & .069 & .162 & 117/117 \\
PPMI-SVD & .341 & .125 & \textbf{.217} & 116/117 \\
SGNS     & .194 & .130 & .065 & 110/117 \\
\hline
\end{tabular}
\caption{Within-frame cohesion across models. Obs.: observed macro-averaged cosine similarity, Null: the mean under permutation, and $\Delta$ denotes their difference. Sig.\ indicates the number of significant frame groups after BH correction ($q < .05$). All global permutation tests yield $p < .001$.}
\label{tab:frame_cohesion}
\end{table}

As shown in Table~\ref{tab:frame_cohesion}, lexical items sharing the same dominant frame exhibit significantly greater cohesion than randomly assigned groups across all 3 models ($p < .001$). PPMI-SVD exhibits the strongest frame-level organisation, followed by direct PPMI and SGNS. At the individual frame level, significant cohesion is observed in the majority of frame groups in all models. This suggests that frame-based organisation is widespread across individual frame groups rather than being driven by a small subset of frames.

To examine the robustness of this organisation across vocabulary sizes and frequency ranges, we repeat the analysis using both cumulative frequency cutoffs and their corresponding non-overlapping frequency bands. We retain the same minimum group size of 10 lexical items and permutation procedure for each selection. Across all cumulative frequency cutoffs and non-overlapping frequency bands, within-frame cohesion remains significantly higher than the corresponding permutation baselines for all 3 models (BH-adjusted $q < .001$). These results suggest that frame-based organisation is robust to the choice of vocabulary cutoff and is not restricted to high-frequency lexical items. Implementations and results are provided in Appendix~\ref{sec:appendix_sensitivity}.

\paragraph{Conceptual-domain-level organisation.}
Beyond individual frames, we investigate whether the semantic spaces exhibit a higher level of organisation reflecting broader conceptual domains. For each dominant-frame group, we construct a centroid by averaging its L2-normalised lexical vectors. We subsequently apply hierarchical agglomerative clustering (HAC) to the centroids of all 117 eligible frame groups using cosine distance and average linkage.

Several conceptually coherent groups consistently emerge across all 3 models. For example, figure~\ref{fig:frame_HAC_SGNS} reveals a quantity and measurement group including \textsc{Cardinal\_numbers}, \textsc{Measure\_duration}, and \textsc{Measure\_linear\_extent}; a temporal group including \textsc{Temporal\_collocation}, \textsc{Temporal\_subregion}, and \textsc{Calendric\_unit}; and a broader spatial group encompassing frames related to geographical features, spatial relations, buildings, and locations. At a fine-grained level, close associations between conceptually related frames are consistently observed across models, such as \textsc{Kinship} and \textsc{Personal\_relationship}, \textsc{Text} and \textsc{Text\_creation}, and \textsc{Motion} and \textsc{Self\_motion}. These recurring patterns suggest that the organisation of frame-based semantic spaces extends beyond individual frames to broader conceptual domains. Importantly, although lexical representations are constructed solely from distributions over individual frames without explicitly encoding inter-frame relations, conceptually interpretable relationships between frames emerge.

To further examine whether the observed conceptual organisation reflects the relational structure encoded in FrameNet, we compare pairwise cosine distances between frame centroids with shortest-path distances in the FrameNet 1.7 network. We compute Spearman's rank correlation between the two distance matrices and assess statistical significance using a Mantel permutation test. Implementation details are provided in Appendix~\ref{sec:appendix_framenet_alignment}.

\begin{table}[t]
\centering
\small
\begin{tabular}{lrr}
\hline
Model & Spearman's $\rho$ & Mantel $p$ \\
\hline
PPMI-SVD & .234 & $<.001$ \\
PPMI     & .232 & $<.001$ \\
SGNS     & .197 & $<.001$ \\
\hline
\end{tabular}
\caption{Correlations between frame-centroid cosine distances and FrameNet shortest-path distances across 6,441 frame pairs.}
\label{tab:framenet_alignment}
\end{table}

As shown in Table~\ref{tab:framenet_alignment}, all 3 models exhibit statistically significant positive correlations. These correlations suggest that the conceptual organisation emerging from corpus-derived word--frame distributions partially reflects the relational structure of FrameNet, even without explicitly incorporating inter-frame relations into the construction of lexical representations.

\subsection{Local Organisation}

\begin{figure*}[htbp]
    \centering
    \includegraphics[width=.7\textwidth]{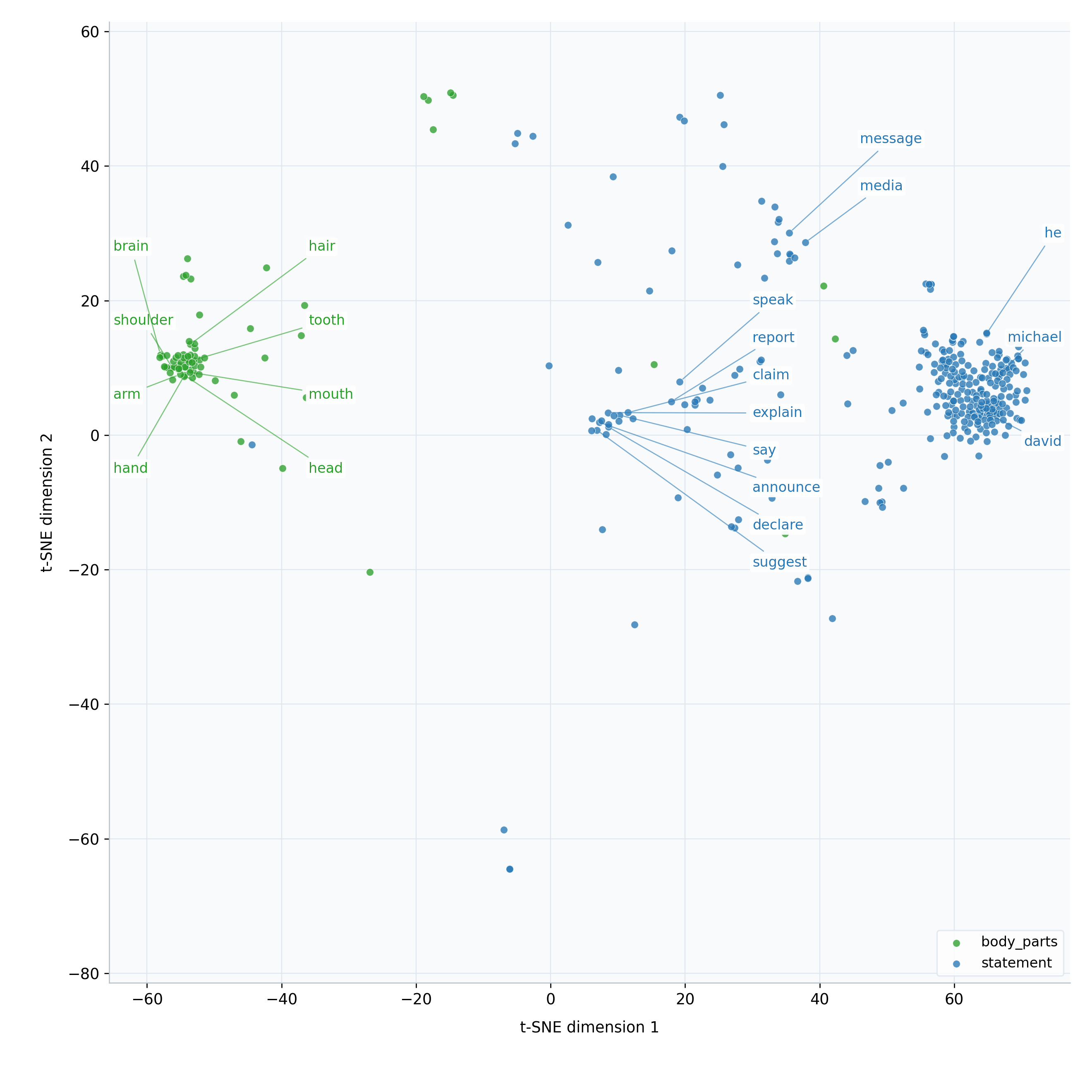}
    \caption{t-SNE visualisation of the frame groups \textsc{Body\_parts} and \textsc{Statement}. Model: PPMI-SVD}
    \label{fig:body_parts_statement_annotated}
\end{figure*}

\begin{figure*}[htbp]
    \centering
    \includegraphics[width=.7\textwidth]{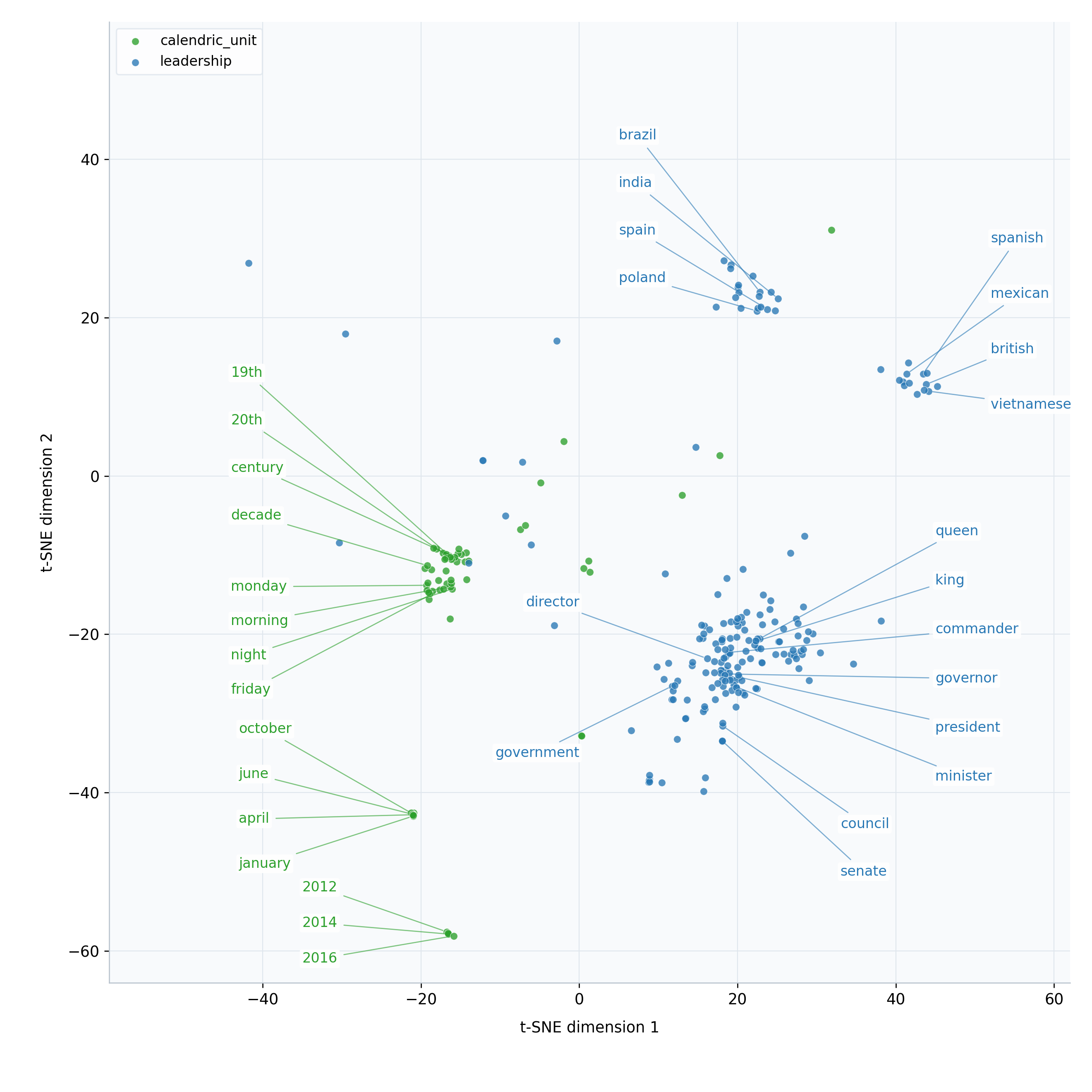}
    \caption{t-SNE visualisation of the frame groups \textsc{Calendric\_unit} and \textsc{Leadership}. Model: PPMI}
    \label{fig:calendric_unit_leadership_annotated}
\end{figure*}
The frame-based organisation is linguistically interpretable. For example, figure~\ref{fig:body_parts_statement_annotated} demonstrates that lexical items such as \textit{brain, shoulder, arm} are grouped within the \textsc{Body\_parts} frame. Importantly, frame groups are not necessarily restricted to semantically similar words or lexical items belonging to the same part of speech. For instance, the \textsc{Statement} group contains both reporting verbs such as \textit{say, report}, and pronouns such as \textit{he} and \textit{who}. Frame-based organisation thus reflects not only lexical similarity but also shared participation in conceptual situations. 

Closer inspection of individual frame groups reveals a fine-grained organisation that appears to reflect lexical and functional similarities. For example, within the \textsc{Statement} group, we observe several subgroups, including reporting verbs (e.g., \textit{say, announce, declare, suggest}), message-related lexical items (e.g., \textit{message, media}), and speakers (e.g., \textit{David, he, Michael}). Similar patterns are observed in Figure~\ref{fig:calendric_unit_leadership_annotated}. 
Within the \textsc{Calendric\_unit} group, lexical items form 
distinct subgroups corresponding to months (e.g., \textit{January, 
April, June, October}), calendar years (e.g., \textit{2012, 2014, 
2016}), and other temporal expressions. Within the \textsc{Leadership} group, we observe subgroups of leadership roles and titles (e.g., \textit{king, queen, president, governor}), country names (e.g., \textit{Brazil, India, Spain, Poland}), and nationality adjectives (e.g., \textit{British, Spanish, Mexican, Vietnamese}). Notably, such fine-grained functional organisation emerges despite the absence of explicit distinctions between frame elements or between the frame trigger and frame elements in the construction of lexical representations.

Taken together, these observations demonstrate that frame-based semantic spaces exhibit different organising principles at different levels. Global organisation is primarily conceptual, with lexical items grouped according to their dominant frames and conceptually related frames forming broader groupings. Local organisation within individual frame groups, in contrast, appears to reflect fine-grained functional similarities.

\section{Conclusion}

In this study, we explored an alternative operationalisation of the Distributional Hypothesis by using semantic frames as distributional contexts for constructing lexical representations. Across both count-based and predictive models, our results demonstrate that distributions over semantic frames alone capture substantial information about lexical meaning, with stronger alignment with similarity than relatedness judgements on WordSim-353.

More importantly, our analyses reveal different organising principles at different levels of the resulting semantic spaces. Global organisation is primarily conceptual, with lexical items grouped according to their dominant frames and conceptually related frames forming broader groupings. This emergent conceptual organisation partially aligns with the relational structure explicitly encoded in FrameNet, as evidenced by significant positive correlations between centroid distances and FrameNet shortest-path distances. Local organisation within individual frame groups, in contrast, appears to reflect finer-grained semantic and functional similarities. Notably, these properties emerge without explicitly encoding inter-frame relations or distinguishing between individual frame elements.

Overall, our findings suggest that distributional contexts need not be defined at the lexical level and that conceptual structures can provide a meaningful and linguistically interpretable basis for distributional modelling.

\section*{Limitations}
This study is limited to English and a single corpus, WikiText-103, 
primarily due to the limited availability of reliable automatic 
frame-semantic parsers for other languages \cite{tat-etal-2026-reframe}. Further research is needed to assess whether the observed semantic organisation generalises across languages, domains, and genres.  Also, as FrameNet remains under development, its incomplete lexical and conceptual coverage constitutes an inherent limitation of FrameNet-based distributional modelling. Furthermore, abstracting away from the distinction between frame evocation and frame-element participation may obscure fine-grained distinctions in lexical usage. Finally, while frame-level organisation is quantitatively assessed, the observed conceptual-domain-level and local functional organisation remain primarily qualitative and warrant further investigation.

\section*{Ethical statement}
The data and all codes used in this study are publicly available. No human data was used, and no human participant was involved in the experiment.

% \section*{Acknowledgments}
% All ideas and core content were developed by the authors then later polished and optimised using ChatGPT. We reviewed all AI-generated content thoroughly and take full responsibility for its accuracy.

% This research is part of CASCADE (101119511), a Horizon Europe MSCA Doctoral Network funded by the European Commission and UKRI.

% We would like to thank the anonymous reviewers for their detailed and informative comments and
% suggestions.

% \section*{Acknowledgments}


\bibliography{custom}

@misc{tat-etal-2026-reframe,
    author = {Anonymous},
    title = {Anonymised for Review},
    year = {2026},
    note = {Reference withheld for double-blind review}
}

@misc{phantat2026synflowmultidimensionaldiachronicsemantic,
    author = {Anonymous},
    title = {Anonymised for Review},
    year = {2026},
    note = {Reference withheld for double-blind review}
}

@misc{phan-tat_synflow_2025,
    author = {Anonymous},
    title = {Anonymised for Review},
    year = {2025},
    note = {Reference withheld for double-blind review}
}

@article{finkelstein_placing_2002,
  title   = {Placing Search in Context: The Concept Revisited},
  author  = {Finkelstein, Lev and Gabrilovich, Evgeniy and
             Matias, Yossi and Rivlin, Ehud and Solan, Zach and
             Wolfman, Gadi and Ruppin, Eytan},
  journal = {ACM Transactions on Information Systems},
  volume  = {20},
  number  = {1},
  pages   = {116--131},
  year    = {2002},
  doi     = {10.1145/503104.503110},
  url     = {https://doi.org/10.1145/503104.503110}
}

@inproceedings{agirre_study_2009,
  title     = {A Study on Similarity and Relatedness Using
               Distributional and {WordNet}-based Approaches},
  author    = {Agirre, Eneko and Alfonseca, Enrique and
               Hall, Keith and Kravalova, Jana and
               Pa{\c{s}}ca, Marius and Soroa, Aitor},
  booktitle = {Proceedings of Human Language Technologies:
               The 2009 Annual Conference of the North American
               Chapter of the Association for Computational Linguistics},
  pages     = {19--27},
  year      = {2009},
  address   = {Boulder, Colorado},
  publisher = {Association for Computational Linguistics},
  url       = {https://aclanthology.org/N09-1003/}
}

@article{hill_simlex-999_2015,
  title   = {{SimLex-999}: Evaluating Semantic Models
             With (Genuine) Similarity Estimation},
  author  = {Hill, Felix and Reichart, Roi and Korhonen, Anna},
  journal = {Computational Linguistics},
  volume  = {41},
  number  = {4},
  pages   = {665--695},
  year    = {2015},
  doi     = {10.1162/COLI_a_00237},
  url     = {https://aclanthology.org/J15-4004/}
}

@inproceedings{nguyen_neural_2016,
    title = {Neural-based Noise Filtering from Word Embeddings},
    author = {Nguyen, Kim Anh and Schulte im Walde, Sabine and Vu, Ngoc Thang},
    booktitle = {Proceedings of COLING 2016, the 26th International Conference on Computational Linguistics: Technical Papers},
    year = {2016},
    month = dec,
    address = {Osaka, Japan},
    publisher = {The COLING 2016 Organizing Committee},
    pages = {2699--2707},
    url = {https://aclanthology.org/C16-1254/}
}

@inproceedings{panigrahi_word2sense_2019,
    title = {{Word2Sense}: Sparse Interpretable Word Embeddings},
    author = {Panigrahi, Abhishek and Simhadri, Harsha Vardhan and Bhattacharyya, Chiranjib},
    booktitle = {Proceedings of the 57th Annual Meeting of the Association for Computational Linguistics},
    year = {2019},
    month = jul,
    address = {Florence, Italy},
    publisher = {Association for Computational Linguistics},
    pages = {5692--5705},
    doi = {10.18653/v1/P19-1570},
    url = {https://aclanthology.org/P19-1570/}
}

@article{gan_semglove_2022,
    title = {{SemGloVe}: Semantic Co-Occurrences for {GloVe} From {BERT}},
    author = {Gan, Leilei and Teng, Zhiyang and Zhang, Yue and Zhu, Linchao and Wu, Fei and Yang, Yi},
    journal = {IEEE/ACM Transactions on Audio, Speech, and Language Processing},
    volume = {30},
    pages = {2696--2704},
    year = {2022},
    doi = {10.1109/TASLP.2022.3197316},
    url = {https://doi.org/10.1109/TASLP.2022.3197316}
}

@article{wang_evaluating_2019,
    title = {Evaluating Word Embedding Models: Methods and Experimental Results},
    author = {Wang, Bin and Wang, Angela and Chen, Fenxiao and Wang, Yuncheng and Kuo, C.-C. Jay},
    journal = {APSIPA Transactions on Signal and Information Processing},
    volume = {8},
    pages = {e19},
    year = {2019},
    doi = {10.1017/ATSIP.2019.12},
    url = {https://doi.org/10.1017/ATSIP.2019.12}
}

@article{lenci_comparative_2022,
	title = {A comparative evaluation and analysis of three generations of {Distributional} {Semantic} {Models}},
	volume = {56},
	issn = {1574-020X, 1574-0218},
	url = {https://link.springer.com/10.1007/s10579-021-09575-z},
	doi = {10.1007/s10579-021-09575-z},
	language = {en},
	number = {4},
	urldate = {2025-05-20},
	journal = {Language Resources and Evaluation},
	author = {Lenci, Alessandro and Sahlgren, Magnus and Jeuniaux, Patrick and Cuba Gyllensten, Amaru and Miliani, Martina},
	month = dec,
	year = {2022},
	pages = {1269--1313},
}

@article{pado_dependency-based_2007,
	title = {Dependency-{Based} {Construction} of {Semantic} {Space} {Models}},
	volume = {33},
	issn = {0891-2017, 1530-9312},
	url = {https://direct.mit.edu/coli/article/33/2/161-199/1942},
	doi = {10.1162/coli.2007.33.2.161},
	language = {en},
	number = {2},
	urldate = {2025-09-09},
	journal = {Computational Linguistics},
	author = {Padó, Sebastian and Lapata, Mirella},
	month = jun,
	year = {2007},
	pages = {161--199},
}

@misc{mikolov_efficient_2013,
	title = {Efficient {Estimation} of {Word} {Representations} in {Vector} {Space}},
	url = {http://arxiv.org/abs/1301.3781},
	doi = {10.48550/arXiv.1301.3781},
	language = {en},
	urldate = {2025-07-31},
	publisher = {arXiv},
	author = {Mikolov, Tomas and Chen, Kai and Corrado, Greg and Dean, Jeffrey},
	month = sep,
	year = {2013},
	note = {arXiv:1301.3781 [cs]},
}

@inproceedings{devlin_bert_2019,
	title = {{BERT}: {Pre}-training of {Deep} {Bidirectional} {Transformers} for {Language} {Understanding}},
	url = {https://api.semanticscholar.org/CorpusID:52967399},
	booktitle = {North {American} {Chapter} of the {Association} for {Computational} {Linguistics}},
	author = {Devlin, Jacob and Chang, Ming-Wei and Lee, Kenton and Toutanova, Kristina},
	year = {2019},
}

@article{schutze_automatic_1998,
	title = {Automatic {Word} {Sense} {Discrimination}},
	volume = {24},
	url = {https://aclanthology.org/J98-1004/},
	number = {1},
	journal = {Computational Linguistics},
	publisher = {MIT Press},
	author = {Schütze, Hinrich},
	editor = {Hirschberg, Julia},
	year = {1998},
	note = {Place: Cambridge, MA},
	pages = {97--123},
}

@inproceedings{baroni_dont_2014,
	address = {Baltimore, Maryland},
	title = {Don't count, predict! {A} systematic comparison of context-counting vs. context-predicting semantic vectors},
	url = {https://aclanthology.org/P14-1023/},
	doi = {10.3115/v1/P14-1023},
	booktitle = {Proceedings of the 52nd {Annual} {Meeting} of the {Association} for {Computational} {Linguistics} ({Volume} 1: {Long} {Papers})},
	publisher = {Association for Computational Linguistics},
	author = {Baroni, Marco and Dinu, Georgiana and Kruszewski, Germán},
	editor = {Toutanova, Kristina and Wu, Hua},
	month = jun,
	year = {2014},
	pages = {238--247},
}

@inproceedings{levy_dependency-based_2014,
	address = {Baltimore, Maryland},
	title = {Dependency-{Based} {Word} {Embeddings}},
	url = {https://aclanthology.org/P14-2050/},
	doi = {10.3115/v1/P14-2050},
	booktitle = {Proceedings of the 52nd {Annual} {Meeting} of the {Association} for {Computational} {Linguistics} ({Volume} 2: {Short} {Papers})},
	publisher = {Association for Computational Linguistics},
	author = {Levy, Omer and Goldberg, Yoav},
	editor = {Toutanova, Kristina and Wu, Hua},
	month = jun,
	year = {2014},
	pages = {302--308},
}

@article{baroni_distributional_2010,
	title = {Distributional {Memory}: {A} {General} {Framework} for {Corpus}-{Based} {Semantics}},
	volume = {36},
	issn = {0891-2017, 1530-9312},
	shorttitle = {Distributional {Memory}},
	url = {https://direct.mit.edu/coli/article/36/4/673-721/2081},
	doi = {10.1162/coli_a_00016},
	language = {en},
	number = {4},
	urldate = {2026-01-24},
	journal = {Computational Linguistics},
	author = {Baroni, Marco and Lenci, Alessandro},
	month = dec,
	year = {2010},
	pages = {673--721},
}

@misc{merity_pointer_2016,
	title = {Pointer {Sentinel} {Mixture} {Models}},
	url = {http://arxiv.org/abs/1609.07843},
	doi = {10.48550/arXiv.1609.07843},
	urldate = {2026-10-21},
	publisher = {arXiv},
	author = {Merity, Stephen and Xiong, Caiming and Bradbury, James and Socher, Richard},
	month = sep,
	year = {2016},
	note = {arXiv:1609.07843 [cs.CL]},
}

@inproceedings{gulordava_distributional_2011,
	address = {Edinburgh, UK},
	title = {A distributional similarity approach to the detection of semantic change in the {Google} {Books} {Ngram} corpus.},
	url = {https://aclanthology.org/W11-2508/},
	booktitle = {Proceedings of the {GEMS} 2011 {Workshop} on {GEometrical} {Models} of {Natural} {Language} {Semantics}},
	publisher = {Association for Computational Linguistics},
	author = {Gulordava, Kristina and Baroni, Marco},
	editor = {Pado, Sebastian and Peirsman, Yves},
	month = jul,
	year = {2011},
	pages = {67--71},
}

@incollection{firth_synopsis_1957,
	address = {Oxford},
	title = {A synopsis of linguistic theory 1930–1955},
	booktitle = {Studies in {Linguistic} {Analysis}},
	publisher = {Basil Blackwell},
	author = {Firth, John Rupert},
	year = {1957},
	pages = {1--32},
}

@article{bullinaria_extracting_2007,
	title = {Extracting semantic representations from word co-occurrence statistics: {A} computational study},
	volume = {39},
	issn = {1554-3528},
	url = {https://doi.org/10.3758/BF03193020},
	doi = {10.3758/BF03193020},
	number = {3},
	journal = {Behavior Research Methods},
	author = {Bullinaria, John A. and Levy, Joseph P.},
	month = aug,
	year = {2007},
	pages = {510--526},
}

@inproceedings{pennington_glove_2014,
	address = {Doha, Qatar},
	title = {{GloVe}: {Global} {Vectors} for {Word} {Representation}},
	url = {https://aclanthology.org/D14-1162/},
	doi = {10.3115/v1/D14-1162},
	booktitle = {Proceedings of the 2014 {Conference} on {Empirical} {Methods} in {Natural} {Language} {Processing} ({EMNLP})},
	publisher = {Association for Computational Linguistics},
	author = {Pennington, Jeffrey and Socher, Richard and Manning, Christopher},
	editor = {Moschitti, Alessandro and Pang, Bo and Daelemans, Walter},
	month = oct,
	year = {2014},
	pages = {1532--1543},
}

@article{bojanowski_enriching_2017,
	title = {Enriching {Word} {Vectors} with {Subword} {Information}},
	volume = {5},
	url = {https://aclanthology.org/Q17-1010/},
	doi = {10.1162/tacl_a_00051},
	journal = {Transactions of the Association for Computational Linguistics},
	publisher = {MIT Press},
	author = {Bojanowski, Piotr and Grave, Edouard and Joulin, Armand and Mikolov, Tomas},
	editor = {Lee, Lillian and Johnson, Mark and Toutanova, Kristina},
	year = {2017},
	note = {Place: Cambridge, MA},
	pages = {135--146},
}

@inproceedings{fillmore_frame_1982,
	address = {Seoul},
	title = {Frame semantics},
	booktitle = {Linguistics in the {Morning} {Calm}: {Selected} {Papers} from {SICOL}-1981},
	publisher = {Hanshin Publishing Co.},
	author = {Fillmore, Charles J.},
	editor = {Korea, The Linguistic Society of},
	year = {1982},
	pages = {111--137},
}

@article{law_diachronic_2019,
	title = {Diachronic frame analysis},
	volume = {11},
	issn = {1876-1933},
	url = {https://www.jbe-platform.com/content/journals/10.1075/cf.00023.law},
	doi = {https://doi.org/10.1075/cf.00023.law},
	number = {1},
	journal = {Constructions and Frames},
	publisher = {John Benjamins},
	author = {Law, James},
	year = {2019},
	note = {Type: Journal Article},
	pages = {43--78},
}

@phdthesis{vais_diachronic_2022,
	address = {Berkeley, CA},
	type = {Doctoral dissertation},
	title = {A {Diachronic} {Application} of {Frame} {Semantics} to {Meaning} {Change} in {Prepositions}: {The} {Case} of {German} mit},
	url = {https://escholarship.org/uc/item/3fv9m9b0},
	school = {University of California, Berkeley},
	author = {Vais, Christine Marie},
	year = {2022},
}

@inproceedings{baker_framenet_2014,
	address = {Baltimore, MD, USA},
	title = {{FrameNet}: {A} {Knowledge} {Base} for {Natural} {Language} {Processing}},
	url = {https://aclanthology.org/W14-3001/},
	doi = {10.3115/v1/W14-3001},
	booktitle = {Proceedings of {Frame} {Semantics} in {NLP}: {A} {Workshop} in {Honor} of {Chuck} {Fillmore} (1929-2014)},
	publisher = {Association for Computational Linguistics},
	author = {Baker, Collin F.},
	editor = {Petruck, Miriam R. L. and de Melo, Gerard},
	month = jun,
	year = {2014},
	pages = {1--5},
}

@inproceedings{marzinotto_semantic_2018,
	address = {Miyazaki, Japan},
	title = {Semantic {Frame} {Parsing} for {Information} {Extraction} : the {CALOR} corpus},
	url = {https://aclanthology.org/L18-1159/},
	booktitle = {Proceedings of the {Eleventh} {International} {Conference} on {Language} {Resources} and {Evaluation} ({LREC} 2018)},
	publisher = {European Language Resources Association (ELRA)},
	author = {Marzinotto, Gabriel and Auguste, Jeremy and Bechet, Frederic and Damnati, Geraldine and Nasr, Alexis},
	editor = {Calzolari, Nicoletta and Choukri, Khalid and Cieri, Christopher and Declerck, Thierry and Goggi, Sara and Hasida, Koiti and Isahara, Hitoshi and Maegaard, Bente and Mariani, Joseph and Mazo, Hélène and Moreno, Asuncion and Odijk, Jan and Piperidis, Stelios and Tokunaga, Takenobu},
	month = may,
	year = {2018},
}

@article{li_joint_2019,
	title = {Joint {Event} {Extraction} {Based} on {Hierarchical} {Event} {Schemas} {From} {FrameNet}},
	volume = {7},
	url = {https://api.semanticscholar.org/CorpusID:71150538},
	journal = {IEEE Access},
	author = {Li, Wei and Cheng, Dezhi and He, Lei and Wang, Yuanzhuo and Jin, Xiaolong},
	year = {2019},
	pages = {25001--25015},
}

@inproceedings{robin_identifying_2023,
	address = {University of the Basque Country, Donostia - San Sebastian, Basque Country},
	title = {Identifying {FrameNet} {Lexical} {Semantic} {Structures} for {Knowledge} {Graph} {Extraction} from {Financial} {Customer} {Interactions}},
	url = {https://aclanthology.org/2023.gwc-1.11/},
	doi = {10.18653/v1/2023.gwc-1.11},
	booktitle = {Proceedings of the 12th {Global} {Wordnet} {Conference}},
	publisher = {Global Wordnet Association},
	author = {Robin, Cécile and Kulkarni, Atharva and Buitelaar, Paul},
	editor = {Rigau, German and Bond, Francis and Rademaker, Alexandre},
	month = jan,
	year = {2023},
	pages = {91--100},
}

@article{chanin_open-source_2023,
	title = {Open-source {Frame} {Semantic} {Parsing}},
	journal = {arXiv preprint arXiv:2303.12788},
	author = {Chanin, David},
	year = {2023},
}

@inproceedings{sikos-pado-2018-using,
    title = "Using Embeddings to Compare {F}rame{N}et Frames Across Languages",
    author = "Sikos, Jennifer  and
      Pad{\'o}, Sebastian",
    editor = "Machonis, Peter  and
      Barreiro, Anabela  and
      Kocijan, Kristina  and
      Silberztein, Max",
    booktitle = "Proceedings of the First Workshop on Linguistic Resources for Natural Language Processing",
    month = aug,
    year = "2018",
    address = "Santa Fe, New Mexico, USA",
    publisher = "Association for Computational Linguistics",
    url = "https://aclanthology.org/W18-3813/",
    pages = "91--101"
}

@article{bruni_multimodal_2014,
  author = {Bruni, Elia and Tran, Nam-Khanh and Baroni, Marco},
  title = {Multimodal Distributional Semantics},
  journal = {Journal of Artificial Intelligence Research},
  year = {2014},
  volume = {49},
  pages = {1--47},
  doi = {10.1613/jair.4135}
}

@article{abdelzaher_comparing_2020,
  author = {Abdelzaher, Esra' M.},
  title = {Comparing Frame Membership, {WordNet}-Based Similarity and Distributional Similarity},
  journal = {Computational Linguistics in the Netherlands Journal},
  year = {2020},
  volume = {10},
  pages = {5--17},
  url = {https://www.clinjournal.org/clinj/article/view/100}
}

@inproceedings{pennacchiotti-etal-2008-automatic,
  title = {Automatic induction of {FrameNet} lexical units},
  author = {Pennacchiotti, Marco and De Cao, Diego and Basili, Roberto and Croce, Danilo and Roth, Michael},
  booktitle = {Proceedings of the 2008 Conference on Empirical Methods in Natural Language Processing},
  year = {2008},
  pages = {457--465},
  publisher = {Association for Computational Linguistics},
  url = {https://aclanthology.org/D08-1048/}
}

@inproceedings{faralli-etal-2018-enriching,
  title = {Enriching Frame Representations with Distributionally Induced Senses},
  author = {Faralli, Stefano and Panchenko, Alexander and Biemann, Chris and Ponzetto, Simone Paolo},
  booktitle = {Proceedings of the Eleventh International Conference on Language Resources and Evaluation ({LREC} 2018)},
  year = {2018},
  publisher = {European Language Resources Association (ELRA)},
  url = {https://aclanthology.org/L18-1093/}
}

@inproceedings{hermann-etal-2014-semantic,
  title = {Semantic Frame Identification with Distributed Word Representations},
  author = {Hermann, Karl Moritz and Das, Dipanjan and Weston, Jason and Ganchev, Kuzman},
  booktitle = {Proceedings of the 52nd Annual Meeting of the Association for Computational Linguistics (Volume 1: Long Papers)},
  year = {2014},
  pages = {1448--1458},
  publisher = {Association for Computational Linguistics},
  doi = {10.3115/v1/P14-1136},
  url = {https://aclanthology.org/P14-1136/}
}

@inproceedings{yamada-etal-2021-semantic,
  title = {Semantic Frame Induction using Masked Word Embeddings and Two-Step Clustering},
  author = {Yamada, Kosuke and Sasano, Ryohei and Takeda, Koichi},
  booktitle = {Proceedings of the 59th Annual Meeting of the Association for Computational Linguistics and the 11th International Joint Conference on Natural Language Processing (Volume 2: Short Papers)},
  year = {2021},
  pages = {811--816},
  publisher = {Association for Computational Linguistics},
  doi = {10.18653/v1/2021.acl-short.102},
  url = {https://aclanthology.org/2021.acl-short.102/}
}

@inproceedings{yamada-etal-2023-semantic,
  title = {Semantic Frame Induction with Deep Metric Learning},
  author = {Yamada, Kosuke and Sasano, Ryohei and Takeda, Koichi},
  booktitle = {Proceedings of the 17th Conference of the European Chapter of the Association for Computational Linguistics},
  year = {2023},
  pages = {1833--1845},
  publisher = {Association for Computational Linguistics},
  doi = {10.18653/v1/2023.eacl-main.134},
  url = {https://aclanthology.org/2023.eacl-main.134/}
}

@inproceedings{baker-lorenzi-2020-exploring,
  title = {Exploring Crosslinguistic Frame Alignment},
  author = {Baker, Collin F. and Lorenzi, Arthur},
  booktitle = {Proceedings of the International FrameNet Workshop 2020: Towards a Global, Multilingual FrameNet},
  year = {2020},
  pages = {77--84},
  publisher = {European Language Resources Association},
  url = {https://aclanthology.org/2020.framenet-1.11/}
}

@inproceedings{kleinbauer_comparing_2018,
  title={Comparing Distributional and Frame Semantic Properties of Words},
  author={Thomas Kleinbauer and Thomas Alexander Trost},
  booktitle={Conference on Natural Language Processing},
  year={2018},
  url={https://api.semanticscholar.org/CorpusID:121165576}
}

\appendix

\section{Appendix A - Data Processing and Embedding Implementation Details}

\subsection{Data Processing}
\label{sec:appendix_data}

The WikiText-103 corpus was divided into articles, stripped of headings and section markup, normalised for Unicode and HTML entities, and corrected for WikiText-specific tokenisation artefacts. The text was detokenised while preserving case and punctuation, segmented into complete sentences.

The corpus was subsequently frame-parsed and structured using the parsing module of SF \cite{phantat2026synflowmultidimensionaldiachronicsemantic, phan-tat_synflow_2025}. This module integrates Frame Semantic Transformer, a T5-based frame semantic parser reported to achieve near state-of-the-art performance on English FrameNet 1.7 \cite{chanin_open-source_2023}. From that, we extracted co-occurrence patterns between lexical items and semantic frames, considering both frame-evoking lexical items and lexical items occurring as part of frame elements. Note that the Frame Elements could be a phrase or even a sentence so we retain only the syntactic head of that Frame Element. These co-occurrence counts were used to construct the count-based models and generate the input files required by \texttt{word2vecf}, including target and context vocabularies and target--context pairs.

\subsection{Vocabulary and Frequency Filtering}
\label{sec:appendix_vocabulary}

To reduce the influence of sparse observations, we retained only 
lexical items with a marginal frequency of at least 100 and 
recalculated both lexical and frame marginals on the retained 
co-occurrence pairs. Given the relatively small frame vocabulary, 
no additional context frequency filtering was applied. After frequency filtering, all 3 models share a vocabulary of 17697 lexical items and are constructed from co-occurrences with 1074 semantic frames.

\subsection{Count-based Models}
\label{sec:appendix_count-training}

Both count-based configurations used lexical items as rows and 
semantic frames as columns. Given a co-occurrence matrix \(M\), 
the association between a lexical item \(w\) and a semantic 
frame \(f\) is calculated as:

\begin{equation}
\operatorname{PPMI}(w,f) = 
\max\left(0, \log\frac{P(w,f)}{P(w)P(f)}\right)
\end{equation}

where the probabilities are estimated from the co-occurrence 
counts. Negative PMI values are replaced with zero, producing 
non-negative association weights. PPMI used the resulting 
association matrix directly as lexical representations, whereas 
PPMI-SVD applied truncated SVD to the same matrix to obtain 
300-dimensional representations.

\subsection{SGNS Models}
\label{sec:appendix_sgns-training}

The filtered co-occurrence counts were expanded into repeated 
training events, with lexical items treated as targets and 
semantic frames as contexts. The SGNS model was trained 
using \texttt{word2vecf} with 300 dimensions, 15 negative samples, 
5 iterations, and 10 threads. Negative samples followed a smoothed 
unigram distribution with exponent 0.75.

\section{Appendix B - Experiments Details and Results}

\subsection{Comparison with Previously Reported Models}
\begin{table*}[htbp]
\centering
\small
\begin{tabular}{lrrrrl}
Model & SimLex-999 & WS-353 & WS-Sim & WS-Rel & Reference \\
\midrule

SemGCN
    & \textbf{.488} & .609 & .659 & .603
    & \cite{gan_semglove_2022} \\
SemGloVe-md
    & .465 & .697 & .800 & .689
    & \cite{gan_semglove_2022} \\
SynGCN
    & .455 & .609 & .732 & .457
    & \cite{gan_semglove_2022} \\
ngram2vec
    & .425 & \textbf{.742} & \textbf{.815} & .678
    & \cite{wang_evaluating_2019} \\
Dict2vec
    & .417 & .694 & .728 & .573
    & \cite{wang_evaluating_2019} \\
Word2GM (tuned)
    & .399 & .669 & .756 & .609
    & \cite{panigrahi_word2sense_2019} \\
SGNS
    & .398 & .716 & .787 & .628
    & \cite{wang_evaluating_2019} \\
Deps
    & .396 & .606 & .657 & .362
    & \cite{gan_semglove_2022} \\
Word2Vec
    & .393 & .732 & .769 & .703
    & \cite{panigrahi_word2sense_2019} \\
Word2Sense
    & .388 & .723 & .747 & .708
    & \cite{panigrahi_word2sense_2019} \\
CBOW
    & .372 & .643 & .740 & .534
    & \cite{wang_evaluating_2019} \\
SG-300 ($X^*$)
    & .371 & .718 & .764 & .669
    & \cite{nguyen_neural_2016} \\
SG-300 ($Z^*$)
    & .365 & .706 & .764 & .644
    & \cite{nguyen_neural_2016} \\
SG-300 ($X$)
    & .361 & .710 & .759 & .661
    & \cite{nguyen_neural_2016} \\
SG-100 ($Z^*$)
    & .359 & .712 & .752 & .681
    & \cite{nguyen_neural_2016} \\

\textbf{Frame-PPMI}
    & .353 & .586 & .719 & .454
    & Ours \\

FastText
    & .352 & .648 & .721 & .564
    & \cite{wang_evaluating_2019} \\
MSSG-6K
    & .351 & .694 & .761 & .607
    & \cite{panigrahi_word2sense_2019} \\
Word2Vec
    & .351 & .616 & .692 & .546
    & \cite{gan_semglove_2022} \\
MSSG-30K
    & .350 & .685 & .753 & .598
    & \cite{panigrahi_word2sense_2019} \\
FastText
    & .349 & .683 & .744 & .654
    & \cite{gan_semglove_2022} \\

\textbf{Frame-PPMI-SVD}
    & .349 & .574 & .712 & .449
    & Ours \\

SG-100 ($X$)
    & .337 & .697 & .745 & .655
    & \cite{nguyen_neural_2016} \\
SG-100 ($X^*$)
    & .332 & .706 & .748 & .660
    & \cite{nguyen_neural_2016} \\
SG-300 ($A$)
    & .329 & .675 & .719 & .634
    & \cite{nguyen_neural_2016} \\
SG-300 ($B$)
    & .327 & .633 & .687 & .562
    & \cite{nguyen_neural_2016} \\
SG-100 ($A$)
    & .325 & .655 & .695 & .602
    & \cite{nguyen_neural_2016} \\
GloVe
    & .324 & .597 & .668 & .559
    & \cite{wang_evaluating_2019} \\
SG-100 ($B$)
    & .319 & .658 & .726 & .622
    & \cite{nguyen_neural_2016} \\
SemGloVe-sd
    & .319 & .560 & .659 & .563
    & \cite{gan_semglove_2022} \\
GloVe-6B
    & .313 & .565 & .646 & .500
    & \cite{gan_semglove_2022} \\
GloVe-100 ($X$)
    & .297 & .529 & .603 & .495
    & \cite{nguyen_neural_2016} \\
Word2GM (original)
    & .293 & .734 & .767 & \textbf{.717}
    & \cite{panigrahi_word2sense_2019} \\
GloVe
    & .282 & .526 & .623 & .555
    & \cite{gan_semglove_2022} \\

\textbf{Frame-SGNS}
    & .256 & .320 & .478 & .163
    & Ours \\

\bottomrule

\bottomrule
\end{tabular}
\caption{Comparison of frame-based models with previously reported results on WordSim-353, its similarity and relatedness subsets, and SimLex-999. Scores are Spearman's rank correlations. Models are sorted by their SimLex-999 scores. Bold values indicate the highest score for each benchmark. As training corpora, model configurations, and evaluation protocols differ across studies, this comparison is indicative rather than controlled.}
\label{tab:lexical_semantic_leaderboard}
\end{table*}

\clearpage
\subsection{Sensitivity Analysis of Frame-level Organisation}
\label{sec:appendix_sensitivity}

To assess the robustness of frame-level organisation, we rank lexical items by their marginal word--frame co-occurrence frequencies and consider two selection strategies: 1) cumulative frequency cutoffs of 1000, 2000, 5000, 10000, and the full vocabulary of 17697 lexical items; and 2) the corresponding non-overlapping frequency bands.

For each selection, we retain dominant-frame groups containing at least 10 lexical items and compute the macro-averaged within-frame cosine similarity in the original embedding space. Statistical significance is assessed using 1000 permutations with a fixed random seed of 42. All lexical items within each selection remain in the permutation pool, although only eligible frame groups contribute to the cohesion statistic. Group sizes are preserved during permutation.

Benjamini--Hochberg correction is applied across the global tests for the different frequency selections within each model and separately across individual frame tests within each selection. Table~\ref{tab:frame_cohesion_sensitivity} reports the difference between observed and expected cohesion under the permutation null ($\Delta$).

\begin{table}[htbp]
\centering
\small
\setlength{\tabcolsep}{4pt}
\begin{tabular}{lrrrr}
\hline
Selection & Frames & PPMI & PPMI-SVD & SGNS \\
\hline
\multicolumn{5}{l}{\textit{Cumulative frequency cutoffs}} \\
\hline
1000   & 19  & .218 & .291 & .071 \\
2000   & 42  & .202 & .276 & .069 \\
5000   & 117 & .162 & .216 & .065 \\
10000  & 193 & .151 & .199 & .084 \\
17697  & 272 & .145 & .188 & .102 \\
\hline
\multicolumn{5}{l}{\textit{Non-overlapping frequency bands}} \\
\hline
1--1000     & 19  & .218 & .291 & .071 \\
1001--2000  & 13  & .179 & .257 & .064 \\
2001--5000  & 72  & .143 & .202 & .071 \\
5001--10000 & 102 & .114 & .158 & .084 \\
10001--17697 & 145 & .095 & .128 & .097 \\
\hline
\end{tabular}
\caption{Sensitivity analysis of frame-level organisation
across cumulative frequency cutoffs and non-overlapping
frequency bands. Frames denotes the number of eligible
frame groups. Values represent the difference between
observed and mean permuted cohesion ($\Delta$).
All global tests yield BH-adjusted $q < .001$.}
\label{tab:frame_cohesion_sensitivity}
\end{table}

\subsection{Alignment with FrameNet Structure}
\label{sec:appendix_framenet_alignment}

We use the same 117 dominant-frame groups as in the main global organisation analysis. For each group, we construct a centroid by averaging its L2-normalised lexical vectors and subsequently normalising the resulting centroid. Pairwise cosine distances between centroids are computed in the original embedding space.

To represent the relational structure of FrameNet, we construct an undirected, unweighted graph from FrameNet 1.7 using NLTK. The graph comprises 1,221 frame nodes and 1,947 distinct edges, encompassing all ten available frame-to-frame relation types. Edge direction and relation type are disregarded, and multiple relations between the same pair of frames are collapsed into a single edge.

Of the 117 eligible frames, 114 belong to the largest connected component of the graph. The remaining three frames (\textsc{Cardinal\_numbers}, \textsc{Ordinal\_numbers}, and \textsc{Increment}) are excluded to ensure finite shortest-path distances between all evaluated frames. This yields 6,441 unordered frame pairs, corresponding to 94.9\% of all possible pairs. Shortest-path distances are computed over the full FrameNet graph, allowing paths to traverse intermediate frames not included in the centroid analysis.

For each model, we compute Spearman's rank correlation between the upper-triangular entries of the centroid cosine-distance matrix and the FrameNet shortest-path distance matrix. To account for the non-independence of pairwise distances, statistical significance is assessed using a one-sided Mantel test with 1,000 permutations and a fixed random seed of 42. Each permutation jointly permutes the rows and corresponding columns of one distance matrix. The empirical $p$-value is calculated as:

\begin{equation}
p = \frac{1 + \sum_{b=1}^{B}
\mathbb{I}(\rho_b \geq \rho_{\mathrm{obs}})}
{B+1},
\end{equation}

where $B=1,000$, $\rho_{\mathrm{obs}}$ is the observed correlation, and $\rho_b$ is the correlation obtained in permutation $b$.

\begin{figure*}[htbp]
    \centering
    \includegraphics[
        width=\textwidth,
        height=0.90\textheight,
        keepaspectratio
    ]{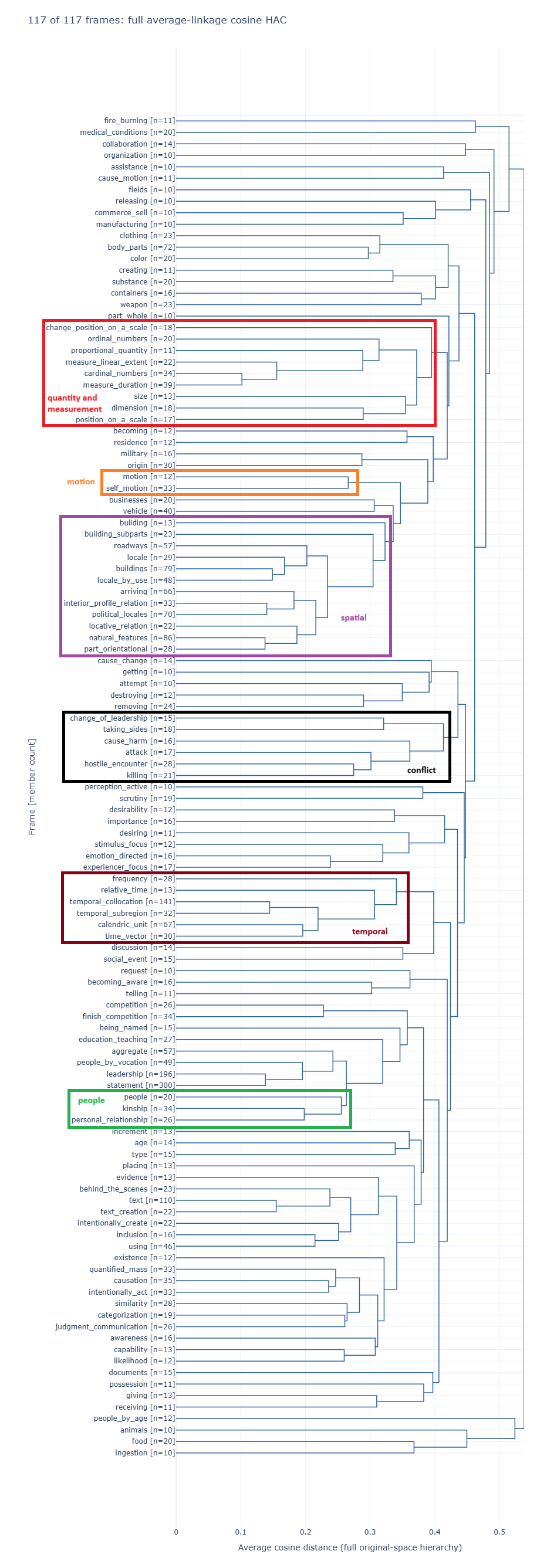}
    \caption{HAC dendrogram of the 117 dominant-frame centroids in the SGNS semantic space, using cosine distance and average linkage. Qualitative inspection of all 3 models reveals several recurring conceptual groupings.}
    \label{fig:frame_HAC_SGNS}
\end{figure*}

\end{document}